\documentclass[10pt,twocolumn,letterpaper]{article}

\usepackage[pagenumbers]{cvpr} 

\usepackage{currfile} 

\usepackage{caption} 

\usepackage{amsthm}
\theoremstyle{plain}
\newtheorem{proposition}{Proposition}

\definecolor{cvprblue}{rgb}{0.21,0.49,0.74}
\usepackage[pagebackref,breaklinks,colorlinks,allcolors=cvprblue]{hyperref}
\usepackage{multirow}
\usepackage{placeins}
\usepackage{tabularx}
\usepackage{marvosym}
\usepackage{hhline}
\usepackage[table]{xcolor}
\usepackage{pifont}
\newcommand{\cmark}{\ding{51}} 
\newcommand{\xmark}{\ding{55}} 

\newcommand{\blfootnote}[1]{
  \begingroup
  \renewcommand\thefootnote{}
  \footnotetext{#1}
  \endgroup
}

\def\confName{CVPR}
\def\confYear{2027}

\title{LaVLA: Learning Latent Reasoning from Evidence–Action Links in Autonomous Driving}

\author{
Dongqian Guo$^{1*}$, \quad Yucheng Zhou$^{1*}$, \quad Xingtai Gui$^{1}$, \quad Jikai Wang$^{1}$, \\
Wencheng Han$^{2}$, \quad Zhongying Qiu$^{3}$, \quad Jianfei Yang$^{3}$, \quad Jianbing Shen$^{1\text{\Letter}}$ \\
$^{1}$SKL-IOTSC, Department of AI, University of Macau \\
$^{2}$School of Control Science and Engineering, Shandong University \\
$^{3}$Farizon Commercial Vehicle Technology Co., Ltd.\\
{\tt\small \{yc67187, jianbingshen\}@um.edu.mo}
}

\begin{document}
\maketitle

\begin{abstract}
Explicit Chain-of-Thought (CoT) reasoning can improve trajectory planning in autonomous driving, but generating reasoning text before the trajectory adds decoding overhead. Latent CoT avoids this text generation, yet uniform reconstruction of full traces does not distinguish their content by planning relevance. We propose LaVLA, a method for learning latent reasoning through supervision construction, decoder capacity control, and evidence-oriented reconstruction. By sampling reasoning traces and trajectories for the same scenes, we find that a higher proportion of evidence--action links, which connect visual evidence to ego actions or driving constraints, is associated with better planning. We construct supervision traces centered on these links. A capacity-based analysis and controlled experiments motivate a lightweight decoder, as larger decoders in this comparison reduce reconstruction loss yet worsen planning. Token-level analysis further shows that uniform reconstruction can emphasize tokens receiving little benefit from the correct latent input. We therefore weight reconstruction toward tokens that are difficult to predict with mismatched latents but recoverable with the correct scene's latents. Experiments on NAVSIM, PAI-AV, and AlpaSim evaluate autoregressive and planner-based trajectory outputs, achieving competitive results. LaVLA requires neither future-frame visual supervision during training nor explicit reasoning-text generation at inference.
\end{abstract}

\blfootnote{$*$ Equal contribution. $\text{\Letter}$ Corresponding author: \textit{Jianbing Shen}.}

\section{Introduction}
\begin{figure}[ht]
    \centering
    \includegraphics[width=\linewidth]{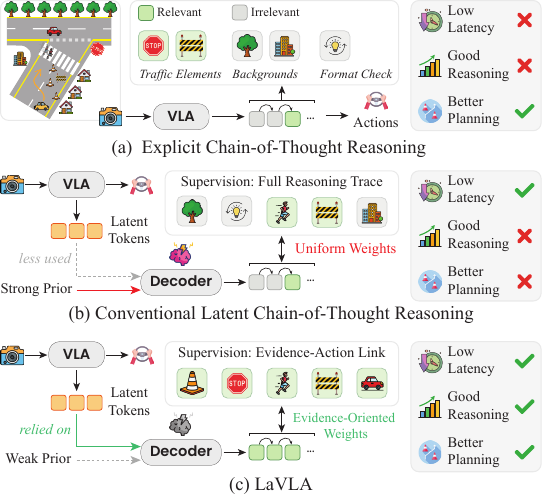}
    \caption{\textbf{Motivation for evidence-oriented latent reasoning.} (a) Explicit CoT generates reasoning text before acting. (b) Full-trace reconstruction with uniform token weights can reward scene-independent text prediction and reduce reliance on latent representations. (c) LaVLA combines evidence--action supervision, a capacity-bounded decoder, and evidence-oriented weights to encourage learning from evidence-oriented reasoning.}
    \label{fig:motivation}
    \vspace{-4mm}
\end{figure}

Chain-of-Thought (CoT) reasoning can improve trajectory planning in Vision-Language-Action (VLA) models for autonomous driving by linking scene observations to driving decisions~\cite{wei2022chain, xu2025llava, li2026drive}. However, generating a reasoning trace token by token before predicting the trajectory introduces additional decoding overhead~\cite{tian2024drivevlm,liu2025reasonplan,luo2026adathinkdrive}. Recent VLA models reduce this overhead by encoding reasoning in latent representations and predicting trajectories without first generating a textual explanation~\cite{tan2025latent,peng2026colavla,luo2026last}. A common way to train latent CoT is to reconstruct reasoning text from latent tokens, as in the language reconstruction objective of OneVL~\cite{lu2026xiaomi}. As shown in~\cref{fig:motivation}, a full trace may describe the planning-relevant traffic elements, mention irrelevant background details, or repeatedly check waypoint formats. Uniform reconstruction assigns the same loss weight to each token, although these details differ in planning relevance and produce different losses and gradients. This raises two connected issues: which reasoning content should compact latent representations preserve, and how should reconstruction train them to preserve it?

We first sample multiple explicit CoT traces and trajectories for the same driving scenes. A higher proportion of sentence-level blocks that connect visual evidence to ego actions or driving constraints is associated with better planning. We call these blocks \emph{evidence--action links}. Removing the links degrades planning in both explicit and latent CoT settings, whereas retaining them alone yields modest gains. Guided by these observations, we construct supervision traces through a three-stage process of generation, verification, and revision, explicitly capturing how evidence supports driving actions.

Selecting better supervision does not ensure that its information is encoded in the latent representations. An auxiliary decoder can also predict text from its parameters and the preceding supervision tokens. In the controlled capacity comparison in~\cref{sec:insight2}, increasing decoder size lowers reconstruction loss but worsens trajectory planning and reduces the loss reduction provided by the latent input of the current scene. Our capacity-based analysis characterizes a lower bound on this predictive contribution at a target reconstruction loss. Together, the analysis and observations motivate a lightweight decoder with scene information supplied only through the latent pathway.

Decoder capacity alone does not determine which tokens drive latent learning. Our token-level analysis shows that uniform reconstruction assigns a substantial share of per-token gradient norms to tokens whose prediction benefits little from the current scene's latent representations. We therefore combine prediction difficulty under mismatched latents with predictability under the correct latents to weight reconstruction. This favors reasoning content supported by the latent representations while reducing the emphasis on tokens that remain difficult to recover from them.

These findings lead to \textbf{LaVLA}, which combines evidence--action supervision, a capacity-bounded auxiliary decoder, and evidence-oriented reconstruction. The decoder is used only during training. At inference, the model obtains latent representations in a single prefill pass and predicts the trajectory without generating an explicit reasoning trace. Training uses current and historical images together with navigation commands, without future-frame visual supervision. We evaluate LaVLA on NAVSIM~\cite{Dauner2024NEURIPS}, PAI-AV~\cite{nvidia_paiav}, and AlpaSim~\cite{nvidia_alpasim} with autoregressive and planner-based trajectory outputs. The two variants achieve 89.6 and 90.2 PDMS on NAVSIM, respectively, while the planner variant obtains the lowest PAI-AV errors and highest aggregate AlpaSim scores among the compared methods. Ablations examine supervision construction, decoder design, and reconstruction weighting.

Our contributions are as follows:
\begin{itemize}
    \item We identify an association between the proportion of evidence--action links and planning quality, and develop a generation--verification--revision pipeline that uses these links to construct latent reasoning supervision.
    \item We analyze how auxiliary decoder capacity affects reconstruction and planning, providing a capacity-based motivation and empirical evidence for a lightweight decoder conditioned only on latent representations.
    \item We introduce evidence-oriented reconstruction weights that combine mismatched-latent prediction difficulty with correct-latent predictability to guide latent learning toward evidence--action reasoning content.
    \item We evaluate LaVLA on three driving benchmarks with two trajectory output mechanisms, and use ablations to assess the contributions of supervision construction, decoder design, and reconstruction weighting.
\end{itemize}

\section{Related Work}

Driving VLA models integrate scene understanding, language reasoning, and action generation~\cite{xu2024drivegpt4,shao2024lmdrive,renz2025simlingo}. Existing approaches either generate trajectories autoregressively~\cite{hwang2024emma,zhou2025autovla} or use VLM decisions and hidden states to condition a separate planner~\cite{jiang2024senna,li2025recogdrive,fu2025orion}. Explicit CoT methods introduce intermediate reasoning, including human decision rationales and causal chains, to support planning~\cite{han2025dme,wang2025alpamayo,sima2024drivelm,wang2025omnidrive}. Adaptive reasoning reduces how often this process is invoked, but still requires token-by-token decoding when reasoning is needed~\cite{luo2026adathinkdrive}. Latent CoT instead represents intermediate reasoning in continuous hidden states, learned through progressive replacement or self-distillation~\cite{hao2024training,shen2025codi}. Reconstruction-based methods train these representations with auxiliary decoders that recover reasoning text~\cite{wei2026sim,chen2026makes}. In autonomous driving, latent reasoning methods compress textual reasoning or use future-scene and combined visual--language supervision~\cite{lin2025futurex,liu2026critiquedrivevlm,tan2025latent,luo2026last,lu2026xiaomi}. LaVLA studies which textual evidence supports planning and how decoder capacity and reconstruction weighting shape latent learning, using evidence--action links without future-frame visual supervision. An extended discussion of related work is provided in the supplementary material.

\section{LaVLA}
\label{sec:analysis}
\label{sec:methods}

\subsection{Problem Formulation}
\label{sec:formulation}

Given visual observations $I$ and a query $q$ containing the historical trajectory and navigation command, a VLA model $\pi_\theta$ predicts a future trajectory $\boldsymbol{\hat{\tau}}$. Explicit CoT decodes reasoning text token by token before predicting the trajectory. Latent CoT instead appends $K$ latent tokens, $Z=(z_k)_{k=1}^{K}$, to the query. A single prefill pass over $[I,q,Z]$ produces their hidden states $\mathbf{h}_Z$ for trajectory prediction without explicit reasoning-text generation:
\begin{equation}
    \boldsymbol{\hat{\tau}} \sim \pi_\theta(\cdot \mid I,q,Z).
    \label{eq:cot}
\end{equation}

During training, an auxiliary text decoder $D_\phi$ reconstructs a supervision trace $R=(r_1,\dots,r_{|R|})$ from $\mathbf{h}_Z$, encouraging planning-relevant reasoning representations. We jointly optimize trajectory prediction and reasoning trace reconstruction:
\begin{equation}
    \mathcal{L} = \mathcal{L}_{\mathrm{traj}}
    + \lambda\sum_{n=1}^{|R|}w_n\left[-\log D_\phi(r_n\mid\mathbf{h}_Z,r_{<n})\right],
    \label{eq:problem}
\end{equation}
where $\mathcal{L}_{\mathrm{traj}}$ is the trajectory loss, $r_{<n}$ is the preceding supervision text, $w_n$ is the token's reconstruction weight, and $\lambda$ balances the objectives. We denote weighted reconstruction by $\mathcal{L}_{\mathrm{rec}}^{R,w}$. The auxiliary decoder is used only during training. The main VLM predicts trajectories directly conditioned on the latent representations during inference. We ask: \textit{How can latent representations better support trajectory planning in autonomous driving?}

\subsection{Evidence--Action Links in Reasoning Traces}
\label{sec:insight1}
\label{sec:methods1}

\begin{figure}[t]
    \centering
    \includegraphics[width=\linewidth]{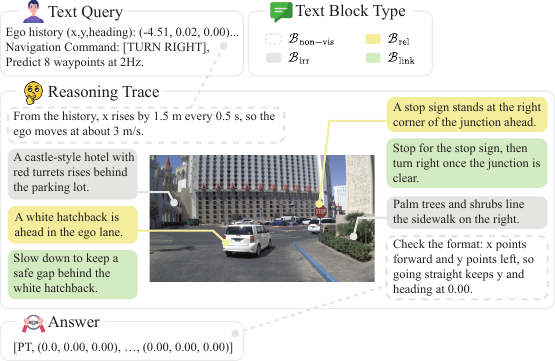}
    \caption{\textbf{Composition of a reasoning trace.} $\mathcal{B}_\mathrm{non\text{-}vis}$ restates ego history or checks the output format; $\mathcal{B}_\mathrm{irr}$ describes planning-irrelevant visual content; $\mathcal{B}_\mathrm{rel}$ describes relevant traffic elements without explaining their effect on the ego action; and $\mathcal{B}_\mathrm{link}$ explicitly connects visual evidence to an ego action or driving constraint.}
    \label{fig:analysis}
\end{figure}

Driving CoT traces mix scene descriptions, action explanations, and output-format checks with different planning relevance. Full-trace reconstruction asks limited-capacity latent representations to support all this content. We analyze its relationship with planning quality to identify what supervision traces should emphasize.
We randomly select 5,000 scenes from NAVSIM~\cite{Dauner2024NEURIPS} and PAI-AV~\cite{nvidia_paiav}, and sample 10 explicit reasoning traces and predicted trajectories per scene using Qwen-Drive-1.0-4B~\cite{zhou2026qwendrive10initialstepvisionlanguage}. GPT-6-Astra~\cite{openai2026gpt6astra} classifies sentence-level blocks using a unified rubric. As illustrated in~\cref{fig:analysis}, the blocks $\mathcal{B}$ form four categories: $\mathcal{B}_\mathrm{non\text{-}vis}$ contains non-visual content, such as ego-history restatements and output-format checks or corrections; $\mathcal{B}_\mathrm{irr}$ contains visual descriptions unrelated to ego planning; $\mathcal{B}_\mathrm{rel}$ contains planning-relevant visual descriptions without explicit links to ego actions; and $\mathcal{B}_\mathrm{link}$ connects visual evidence to ego actions or driving constraints. We call the last category \emph{evidence--action links}. For example, ``There is a pedestrian ahead'' describes a relevant element, whereas ``The pedestrian is entering the ego vehicle's path, so the vehicle should slow down and yield'' links evidence to action.

\begin{figure}[t]
    \centering
    \includegraphics[width=\linewidth]{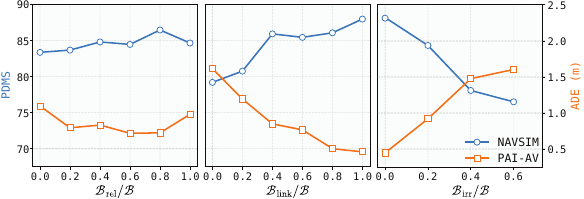}
    \caption{\textbf{Relationship between reasoning trace composition and planning performance.}}
    \label{fig:analysis1}
\end{figure}

We relate block-category proportions to planning performance in~\cref{fig:analysis1}. Evidence--action links show a positive association, relevant visual descriptions a weaker positive association, and irrelevant descriptions a negative association. Repeated waypoint and output-format checks lengthen traces without improving planning. Their count correlates with trace token count at 0.902 and planning performance at $-0.788$. These findings favor supervision linking visual evidence to actions over additional descriptive detail.

To test these links in explicit and latent CoT, we select each scene's trace with the highest link proportion and form three supervision variants: the full trace, the trace without links, and the links alone. For each variant and CoT setting, we fine-tune Qwen3.5-4B~\cite{qwen3.5} for one epoch and evaluate on NAVSIM's \textit{navtest} split and OneVL's 700-frame PAI-AV test set~\cite{lu2026xiaomi}. Latent CoT uses eight latent tokens and a Qwen3.5-0.8B auxiliary decoder.
As shown in~\cref{tab:table1}, removing links degrades planning in both CoT settings, while retaining only links yields modest gains. This supports centering supervision on evidence--action links and reducing irrelevant visual descriptions and repeated format checks.

\begin{table}[t]
    \centering
    \small
    \setlength{\tabcolsep}{5pt}
    \begin{tabular*}{\columnwidth}{@{\extracolsep{\fill}}lcccc@{}}
    \toprule
    \multirow{2}{*}{Supervision $R$}
        & \multicolumn{2}{c}{PDMS$\uparrow$}
        & \multicolumn{2}{c}{ADE (m)$\downarrow$} \\
    \cmidrule(lr){2-3}\cmidrule(lr){4-5}
         & Explicit & Latent & Explicit & Latent \\
    \midrule
    $\mathcal{B}$ & 82.92 & 82.76 & 1.14 & 1.21 \\
    w/o. $\mathcal{B}_\mathrm{link}$ & 82.31 & 81.45 & 1.19 & 1.36 \\
    only $\mathcal{B}_\mathrm{link}$ & 83.27 & 83.05 & 0.97 & 1.10 \\
    \bottomrule
    \end{tabular*}
    \caption{\textbf{Effect of evidence--action links on explicit and latent CoT.} PDMS is evaluated on NAVSIM and ADE on PAI-AV.}
    \label{tab:table1}
\end{table}

\begin{figure}[t]
    \centering
    \includegraphics[width=\linewidth]{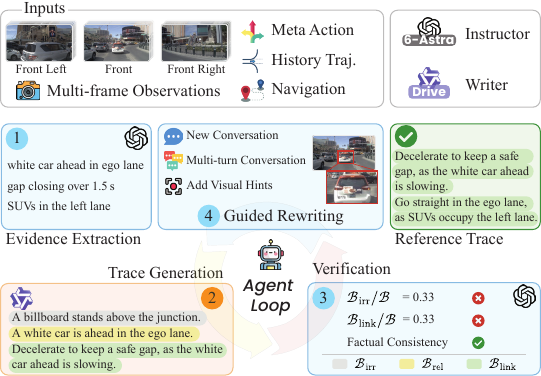}
    \caption{\textbf{Construction of evidence--action link supervision.} The instructor extracts visual evidence, guides trace generation, verifies the result, and requests revisions when needed.}
    \label{fig:data_pipeline}
\end{figure}

The pipeline in~\cref{fig:data_pipeline} constructs supervision traces $R$ centered on evidence--action links from current and historical images, navigation commands, and high-level meta-actions. Heuristic rules derive meta-actions from ground-truth future trajectories to specify the actions to explain: going straight, turning, or changing lanes laterally, and maintaining speed, stopping, accelerating, or decelerating longitudinally. Generation uses these labels but no future images. GPT-6-Astra instructs evidence extraction, guides generation, and verifies traces; Qwen-Drive-1.0-4B writes and revises them.
Using a fixed prompt, the instructor extracts visual evidence and its changes across historical frames. It combines this evidence with the navigation command and meta-actions and selects images for the writer. Qwen-Drive then explains how the evidence supports the action or constrains the ego motion. The instructor classifies sentence-level blocks with the same rubric, measures link and irrelevant-description proportions, and checks factual consistency against the images and action labels. Acceptance requires at least 90\% link blocks, no irrelevant visual descriptions, and no detected factual errors.

For rejected traces, the instructor guides revision through a new conversation, specific feedback in the existing conversation, or boxes around key objects and enlarged image crops. Verification and revision run for at most five rounds. If no trace meets all criteria, we retain the one with the highest link proportion among those with no detected factual errors.
Evidence--action links are associated with better planning, and using them as the main supervision content improves both explicit and latent CoT planning.

\subsection{Capacity-Bounded Latent Decoder}
\label{sec:insight2}
\label{sec:methods2}

We next examine how decoder capacity shapes latent learning. A stronger decoder may reconstruct text more accurately from its parameters and the supervision prefix, reducing reliance on scene information in the latents. We analyze this trade-off to motivate a capacity-bounded decoder.
For a supervision trace $R=(r_1,\dots,r_{|R|})$, the teacher-forced loss for token $r_n$ is
\begin{equation}
    \ell_n(\mathbf{h}_Z)=-\log D_\phi(r_n\mid\mathbf{h}_Z,r_{<n}),
    \label{eq:per_token_loss}
\end{equation}
where $\mathbf{h}_Z$ contains the current scene's latent representations and $r_{<n}$ is the supervision prefix. We use uniform weights $w_n=1$ throughout this analysis and define the mean trace loss as
\begin{equation}
    \bar\ell(\mathbf{h}_Z)=\frac{1}{|R|}\sum_{n=1}^{|R|}\ell_n(\mathbf{h}_Z).
    \label{eq:per_token_avg_loss}
\end{equation}
To measure reliance on the correct scene, we fix the supervision trace and replace $\mathbf{h}_Z$ with another scene's representations $\tilde{\mathbf{h}}_Z$. We define
\begin{equation}
\begin{aligned}
    g_n &= \ell_n(\tilde{\mathbf{h}}_Z)-\ell_n(\mathbf{h}_Z),\quad G=\sum_{n=1}^{|R|}g_n, \\
    \bar G &= \frac{G}{|R|}=\bar\ell(\tilde{\mathbf{h}}_Z)-\bar\ell(\mathbf{h}_Z).
\end{aligned}
\label{eq:latent_contribution}
\end{equation}
Here, $g_n$ measures the token-level loss reduction from correct rather than mismatched latents, while $G$ and $\bar G$ are its sum and mean over the trace. These quantities measure the decoder's use of latents from the current scene. We refer to these quantities as latent contributions.

To characterize reconstruction without scene-specific latents, let $\mathcal{D}_c$ be a decoder family with capacity bounded by $c$, with $\mathcal{D}_{c_1}\subseteq\mathcal{D}_{c_2}$ whenever $c_1\le c_2$. For a latent vector $\mathbf u$ shared across scenes, define
\begin{equation}
    B(c)=\inf_{D_\phi\in\mathcal{D}_c}\;\inf_{\mathbf u}\;
    \mathbb{E}_R\!\left[\bar\ell_{D_\phi}(\mathbf u)\right].
    \label{eq:loss_floor}
\end{equation}
Thus, $B(c)$ is the expected reconstruction-loss floor under this capacity limit without the current scene latent input.

\begin{proposition}[Capacity-Constrained Lower Bound on Latent Contribution]
For any $D_\phi\in\mathcal{D}_c$, if the mismatched representations $\tilde{\mathbf h}_Z$ are independent of the supervision trace $R$ and the relevant expected losses are finite, then
\begin{equation}
    \mathbb{E}[\bar G]\ge B(c)-\mathbb{E}[\bar\ell(\mathbf h_Z)].
    \label{eq:latent_bound}
\end{equation}
In particular, if the decoder achieves a target reconstruction loss $\mathbb{E}[\bar\ell(\mathbf h_Z)]\le\varepsilon$, then
\begin{equation}
    \boxed{\mathbb{E}[\bar G]\ge B(c)-\varepsilon.}
    \label{eq:latent_target_bound}
\end{equation}

\end{proposition}

\begin{proof}
By the definition of $B(c)$, any fixed scene-independent vector $\mathbf u$ satisfies $\mathbb{E}_R[\bar\ell_{D_\phi}(\mathbf u)]\ge B(c)$. Since $\tilde{\mathbf h}_Z$ is independent of $R$, averaging over the mismatched representations preserves this bound:
\begin{equation}
    \mathbb{E}[\bar\ell(\tilde{\mathbf h}_Z)]\ge B(c).
\end{equation}
Subtracting the expected loss under the correct latent representations gives~\cref{eq:latent_bound}, and the target-loss condition yields~\cref{eq:latent_target_bound}.
\end{proof}

When $B(c)>\varepsilon$, decoder parameters and the text prefix alone cannot achieve the reconstruction target, so latents must provide additional predictive benefit. Expanding the decoder family makes $B(c)$ non-increasing with capacity; restricting capacity can raise this floor and require greater latent contribution at the same target.

Using link-only supervision and the setup in~\cref{sec:insight1}, we replace the Qwen3.5-0.8B decoder with its 2B and 4B counterparts~\cite{qwen3.5}, keeping all other settings fixed. Decoders receive only latents and the supervision prefix, without images or text queries. We measure correct- and mismatched-latent losses, mean latent contribution, and trajectory planning performance after training.

\begin{table}[t]
    \centering
    \small
    \setlength{\tabcolsep}{2.5pt}
    \resizebox{\columnwidth}{!}{
    \begin{tabular}{@{}ccccccccc@{}}
    \toprule
    \multirow{2}{*}{Params} & \multicolumn{3}{c}{Train} & \multicolumn{3}{c}{Test} & \multirow{2}{*}{PDMS$\uparrow$} & \multirow{2}{*}{ADE(m)$\downarrow$} \\
    \cmidrule(lr){2-4}\cmidrule(lr){5-7}
     & $\bar\ell(\mathbf h_Z)$ & $\bar\ell(\tilde{\mathbf h}_Z)$ & $\bar G$ & $\bar\ell(\mathbf h_Z)$ & $\bar\ell(\tilde{\mathbf h}_Z)$ & $\bar G$ & & \\
    \midrule
    0.8B & 0.597 & 1.435 & 0.838 & 0.843 & 1.865 & 1.022 & 83.05 & 1.10 \\
    2B & 0.502 & 1.106 & 0.604 & 0.655 & 1.613 & 0.958 & 81.03 & 1.17 \\
    4B & 0.482 & 1.031 & 0.549 & 0.643 & 1.394 & 0.751 & 79.64 & 1.28 \\
    \bottomrule
    \end{tabular}}
    \caption{\textbf{Effect of auxiliary decoder capacity on reconstruction and planning.} Reconstruction losses and average contributions are reported in nats per token, measured at the final checkpoint.}
    \label{tab:decoder}
\end{table}

As shown in~\cref{tab:decoder}, increasing decoder size from 0.8B to 4B lowers correct-latent loss from 0.597 to 0.482 on training data and from 0.843 to 0.643 on test data. Yet PDMS falls from 83.05 to 79.64 and ADE rises from 1.10 to 1.28. Thus, better reconstruction does not bring better planning.
Larger decoders also reconstruct better with another scene's latents. Training mismatch loss falls from 1.435 to 1.031, more than correct-latent loss, while $\bar G$ drops from 0.838 to 0.549. Test $\bar G$ likewise falls from 1.022 to 0.751. Latent contribution and planning performance share the same pattern across all three sizes, with 0.8B highest on both. This supports the theoretical motivation: greater capacity can improve text prediction while reducing reliance on the latents.

\begin{figure}[t]
    \centering
    \includegraphics[width=\linewidth]{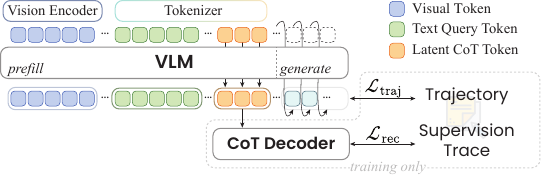}
    \caption{\textbf{Overview of the LaVLA architecture.} Visual, query, and latent tokens are processed in a single prefill pass before autoregressive trajectory generation. During training, the auxiliary decoder only reconstructs supervision traces from projected latent representations.}
    \label{fig:model}
\end{figure}

We therefore constrain both decoder capacity and input pathways. As shown in~\cref{fig:model}, hidden states at latent token positions are linearly projected into the decoder's embedding space:
\begin{equation}
    \mathbf h_Z=\mathbf h_{\mathrm{vlm}}[\mathrm L_Z],\qquad
    \mathbf h_D=\operatorname{Proj}(\mathbf h_Z),
    \label{eq:proj}
\end{equation}
where $\mathrm L_Z$ denotes latent token positions. The projected latents prefix the supervision-token embeddings, forming the decoder input
\begin{equation}
    [\mathbf h_D;\,e(r_1);\dots;e(r_{|R|-1})],
    \label{eq:decoder_input}
\end{equation}
where $e(\cdot)$ is token embedding. The decoder receives no additional inputs, so scene observations enter only through the latent pathway, limiting opportunities to bypass it.
We jointly train a Qwen3.5-0.8B decoder with the main VLM, while limited capacity aims to restrict prediction from parameters and the text prefix alone. This choice follows~\cref{tab:decoder}, where 0.8B achieves the highest latent contribution and best planning. The decoder supplies training supervision and is unused at inference. In these comparisons, restricting capacity increases reliance on correct latents and improves planning.

\subsection{Evidence-Oriented Reasoning Reconstruction}
\label{sec:insight3}
\label{sec:methods3}

Restricted capacity encourages reliance on latents but does not select which tokens drive learning. Uniform cross-entropy~\cite{wei2026sim,lu2026xiaomi} weights all tokens equally, regardless of whether scene evidence can reduce their prediction errors. We analyze token gradients to design evidence-oriented weights.
For the 0.8B decoder from~\cref{sec:insight2}, we fix the supervision trace $R$ and perform teacher-forced decoding with current scene latents $\mathbf h_Z$ or another scene's latents $\tilde{\mathbf h}_Z$. The probabilities of reference token $r_n$ are
\begin{equation}
    p_n=e^{-\ell_n(\mathbf h_Z)},\qquad
    \tilde p_n=e^{-\ell_n(\tilde{\mathbf h}_Z)}.
    \label{eq:token_probabilities}
\end{equation}
We quantify each token's training signal at the latents by
\begin{equation}
    \kappa_n=\big\|\nabla_{\mathbf h_Z}\ell_n(\mathbf h_Z)\big\|_F,
    \label{eq:latent_token_gradient}
\end{equation}
where the Frobenius norm spans all feature dimensions of the $K=8$ latent tokens.

We define three diagnostic groups. \emph{Prior tokens}, with $\tilde p_n\ge 0.5$, are predictable with mismatched latents. \emph{Cue tokens} satisfy $\tilde p_n<0.5$ and either $p_n\ge 0.5$ or $g_n\ge 1$, becoming sufficiently predictable or substantially better predicted with current latents. The remaining \emph{residual tokens} are difficult to predict and benefit little from correct latents.

\begin{figure}[t]
    \centering
    \includegraphics[width=\linewidth]{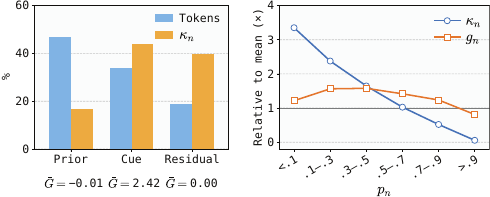}
    \caption{\textbf{Token-level gradients and latent contribution under uniform cross-entropy.} Left: token fractions and shares of summed per-token gradient norms; labels below report $\bar{G}$. Right: mean gradient norm and $g_n$ across $p_n$ bins, each normalized by its overall mean.}
    \label{fig:analysis2}
\end{figure}

In~\cref{fig:analysis2} (left), residual tokens comprise approximately 19\% of tokens but about 40\% of the sum of per-token gradient norms, with near-zero mean latent contribution. Their mean gradient norm is 2.1 times the overall mean, versus 1.3 for cue tokens. The right panel bins tokens by $p_n$. From $p_n<0.1$ to $p_n>0.9$, mean gradient norm falls from 3.35 to 0.06 times its overall mean, while mean latent contribution remains between 0.8 and 1.6 times its overall mean. Large gradients can therefore arise from tokens receiving little benefit from correct latents.
For cross-entropy, the gradient satisfies
\begin{equation}
    \nabla_{\mathbf h_Z}\ell_n(\mathbf h_Z)
    =-\frac{1}{p_n}\nabla_{\mathbf h_Z}p_n.
    \label{eq:ce_probability_gradient}
\end{equation}
As $p_n$ decreases, $1/p_n$ increases. With the observed gradient distribution, this motivates downweighting tokens that remain difficult to recover from the current latents.

We weight reconstruction with two factors. Mismatched-latent loss $\ell_n(\tilde{\mathbf h}_Z)$ measures prediction difficulty without the correct scene's latents. We compute it by shifting latents across batch examples and running an additional gradient-free decoder pass. Low loss indicates predictability without correct latents. High loss may reflect scene dependence or general prediction difficulty, so it alone cannot identify useful supervision.
The second factor, $p_n^{\alpha}$ with $\alpha\in(0,1]$, downweights tokens with low probability even under correct latents. Setting $\alpha<1$ retains more weight for tokens still being learned than using $p_n$ directly. Together, the factors favor tokens that are difficult with mismatched latents but recoverable with correct latents:
\begin{equation}
    \hat w_n=\operatorname{sg}\!\left[p_n^{\alpha}
        \ell_n(\tilde{\mathbf h}_Z)\right],\qquad
    w_n=\frac{\hat w_n}{\frac{1}{|R|}\sum_{j=1}^{|R|}\hat w_j},
    \label{eq:evidence_weights}
\end{equation}
\begin{equation}
    \mathcal L_{\mathrm{rec}}^{R,w}
    =\sum_{n=1}^{|R|}w_n\ell_n(\mathbf h_Z),
    \label{eq:evidence_reconstruction}
\end{equation}
where $\operatorname{sg}[\cdot]$ stops gradients through the entire weighting term, preventing the model from lowering the current-step loss by directly changing its weights. Per-trace normalization to mean one preserves the token-weight scale. Also, the probability factor has the local gradient interpretation
\begin{equation}
    \operatorname{sg}[p_n^{\alpha}]\,
    \nabla\ell_n(\mathbf h_Z)
    =-\frac{1}{\alpha}\nabla p_n^{\alpha}.
    \label{eq:weighted_probability_gradient}
\end{equation}
Holding mismatch losses and normalization fixed within an update, weighted reconstruction has the same update direction as maximizing a mismatch-loss-weighted sum of $p_n^{\alpha}$.
At the checkpoint in~\cref{fig:analysis2}, applying~\cref{eq:evidence_weights} with $\alpha=0.5$ within a single training step redistributes per-token gradient norms. The prior-token share falls from 16.6\% to 3.6\%, the residual-token share from 39.7\% to 23.8\%, and the share for tokens with $g_n\ge 1$ rises from 40.0\% to 70.0\%.
Uniform reconstruction assigns substantial per-token gradient norms to tokens benefiting little from correct latents. Combining mismatch difficulty with correct-latent predictability redirects this signal toward reasoning supported by the scene's representations.

\begin{table*}[t]
    \centering
    \small
    \setlength{\tabcolsep}{4pt}
    \begin{tabularx}{\textwidth}{lc>{\raggedleft\arraybackslash}X>{\raggedleft\arraybackslash}X>{\raggedleft\arraybackslash}X>{\raggedleft\arraybackslash}X>{\raggedleft\arraybackslash}X>{\raggedleft\arraybackslash}X}
        \toprule
        Method & CoT & NC & DAC & TTC & Comfort & EP & PDMS$\uparrow$ \\
        \midrule
        \multicolumn{8}{@{}l}{\textit{Reference baselines}} \\
        Constant Velocity & -- & 68.0 & 57.8 & 50.0 & 100.0 & 19.4 & 20.6 \\
        Ego Status MLP & -- & 93.0 & 77.3 & 83.6 & 100 & 62.8 & 65.6 \\
        Human Driver & -- & 100.0 & 100.0 & 100.0 & 99.9 & 87.5 & 94.8 \\
        \midrule
        \multicolumn{8}{@{}l}{\textit{Autoregressive textual trajectory output (SFT)}} \\
        Coconut~\cite{hao2024training} & Implicit & -- & -- & -- & -- & -- & 84.8 \\
        CODI~\cite{shen2025codi} & Implicit & -- & -- & -- & -- & -- & 83.9 \\
        SIM-CoT~\cite{wei2026sim} & Implicit & -- & -- & -- & -- & -- & 84.2 \\
        ReCogDrive~\cite{li2025recogdrive} & -- & 97.6 & 93.1 & 92.7 & 100.0 & 79.1 & 84.1 \\
        Curious-VLA~\cite{chen2026curiousvla} & -- & 98.3 & 95.1 & 97.6 & 98.3 & 86.5 & 87.6 \\
        AutoVLA~\cite{zhou2025autovla} & Explicit & 96.9 & 92.4 & 88.1 & 99.9 & 81.9 & 80.5 \\
        ELF-VLA~\cite{luo2026unleashing} & Explicit & 98.5 & 95.5 & 95.3 & 100.0 & 81.2 & 87.4 \\
        GeoCoTDrive~\cite{gui2026geocotdrive} & Explicit & 98.4 & 95.6 & 95.0 & 100.0 & 81.6 & 87.6 \\
        AdaThinkDrive~\cite{luo2026adathinkdrive} & Explicit & 98.9 & 95.3 & 96.0 & 100.0 & 80.6 & 87.5 \\
        Qwen-Drive-1.0-4B-SFT-VQA~\cite{zhou2026qwendrive10initialstepvisionlanguage} & Explicit & 98.6 & 94.4 & 94.9 & 100.0 & 79.3 & 86.0 \\
        LaST-VLA-8B~\cite{luo2026last} & Implicit & 98.7 & 95.4 & 95.6 & 100.0 & 80.5 & 87.3 \\
        OneVL~\cite{lu2026xiaomi} & Implicit & 98.5 & 96.9 & 95.8 & 100.0 & 82.2 & 88.8 \\
        \rowcolor{blue!6}
            \textbf{LaVLA} & Implicit & 98.7 & 98.9 & 95.9 & 100.0 & 84.5 & \textbf{89.6} \\
        \midrule
        \multicolumn{8}{@{}l}{\textit{Planner-based continuous trajectory output (SFT)}} \\
        DiffusionDrive~\cite{liao2025diffusiondrive} & -- & 98.2 & 96.2 & 94.7 & 100.0 & 82.2 & 88.1 \\
        SGDrive~\cite{li2026sgdrive} & -- & 98.6 & 95.1 & 95.4 & 100.0 & 81.2 & 87.4 \\
        ReCogDrive~\cite{li2025recogdrive} & -- & 98.1 & 94.7 & 94.2 & 100.0 & 80.9 & 86.5 \\
        Qwen-Drive-1.0-4B-SFT~\cite{zhou2026qwendrive10initialstepvisionlanguage} & Explicit & 98.4 & 96.6 & 94.7 & 100.0 & 82.4 & 88.2 \\
        \rowcolor{blue!6}
            \textbf{LaVLA + Planner} & Implicit & 98.9 & 96.1 & 95.9 & 100.0 & 86.2 & \textbf{90.2} \\
        \bottomrule
    \end{tabularx}
    \caption{\textbf{Trajectory planning on NAVSIM v1.} NC: no at-fault collisions; DAC: drivable-area compliance; TTC: time-to-collision; EP: ego progress. Higher is better for all scores. Bold PDMS marks the best result within each group; dashes denote unreported values or inapplicable CoT labels.}
    \vspace{-4mm}
    \label{tab:benchmark_navsim_v1}
\end{table*}

\subsection{Training and Inference}
\label{sec:latent_training}

As shown in~\cref{fig:model}, we append $K$ learnable tokens $Z=(z_k)_{k=1}^{K}$ to current and historical observations $I$ and a text query $q$ containing the historical trajectory and navigation command. One prefill pass over $x=[I,q,Z]$ produces the latent states $\mathbf h_Z$. 

The main VLM predicts trajectories, while the auxiliary decoder reconstructs $R$ from linearly projected latents. Joint training minimizes
\begin{equation}
    \mathcal L=\mathcal L_{\mathrm{traj}}+
    \lambda\,\mathcal L_{\mathrm{rec}}^{R,w},
    \label{eq:objective}
\end{equation}
where $\mathcal L_{\mathrm{traj}}$ is the autoregressive language-modeling loss for trajectories, $\mathcal L_{\mathrm{rec}}^{R,w}$ is weighted reconstruction from~\cref{eq:evidence_reconstruction}, and $\lambda$ balances them. Reconstruction gradients reach the latents through the decoder and projection layer.
Training proceeds in three stages: (1) LoRA fine-tuning adapts the pretrained driving VLM to the latent-token and trajectory-answer format; (2) with the main VLM frozen, the decoder and projection layer are trained using uniform reconstruction weights; and (3) all three modules are jointly trained with~\cref{eq:objective} and the weights in~\cref{sec:insight3}. Weight computation requires one additional gradient-free decoder pass with batch-shifted latents.
At inference, the prefill pass is followed by autoregressive trajectory generation, without explicit reasoning text or use of the auxiliary decoder, reference trace, or reconstruction weights. For LaVLA + Planner, a diffusion-based planner instead predicts trajectories from the backbone's hidden states; it is trained by imitation learning after the three stages.

\section{Experiments}
\label{sec:exp}
\subsection{Experimental Setup}
\label{sec:experimental_setup}
We evaluate LaVLA on NAVSIM v1~\cite{Dauner2024NEURIPS} using PDMS and its components, on PAI-AV~\cite{nvidia_paiav} using ADE and FDE on OneVL's 700-frame test set~\cite{lu2026xiaomi}, and in closed loop on 300 PAI-AV-NuRec 26.02 scenarios~\cite{nvidia_paiav_nurec} using AlpaSim~\cite{nvidia_alpasim}. Models are trained separately on NAVSIM and PAI-AV. Each input contains 12 images from front, front-left, and front-right cameras over the current and three historical frames, together with ego history and a navigation command. The model predicts eight waypoints over 4\,s. We use Qwen-Drive-1.0-4B~\cite{zhou2026qwendrive10initialstepvisionlanguage} as the main VLM, eight latent tokens, and a Qwen3.5-0.8B auxiliary decoder~\cite{qwen3.5}, following the three-stage training procedure in~\cref{sec:latent_training}. Training uses 16 NVIDIA A800-SXM4-80GB GPUs, a global batch size of 64, and a learning rate of $10^{-4}$. The three stages run for one, one, and five epochs, respectively. Stage-one LoRA uses rank 8 and a scaling parameter of 16, with the vision encoder and visual alignment module frozen. In stage three, we set $\lambda=0.1$ to balance two objectives. We use 85,109 training examples for each dataset, with 18,179 validation scenes and 12,146 test scenes on NAVSIM. Images are sampled at 2\,Hz over 1.5\,s of history. Navigation commands are provided by NAVSIM and derived from lateral action labels on PAI-AV. The PAI-AV-trained model is evaluated directly in AlpaSim. Training takes approximately 3, 3.5, and 20 hours for the three stages, respectively. After these stages, we train the diffusion planner by imitation learning on the final-layer hidden states of the query and latent tokens. Detailed dataset and evaluation protocols, input configurations, metrics, and implementation settings are provided in the supplementary material.

\subsection{Main Results}
\label{sec:main_results}

We compare autoregressive LaVLA and LaVLA + Planner on NAVSIM, PAI-AV, and AlpaSim.

\noindent\textbf{Planning on NAVSIM.}
In~\cref{tab:benchmark_navsim_v1}, LaVLA reaches 89.6 PDMS, exceeding OneVL by 0.8 points, while LaVLA + Planner reaches 90.2, compared with 88.2 for Qwen-Drive-SFT. These gains support the learned representations across both trajectory output mechanisms.

\noindent\textbf{Open-loop evaluation on PAI-AV.}
As shown in~\cref{tab:benchmark_pai_av}, LaVLA + Planner achieves the lowest errors, with 1.21\,m ADE and 3.88\,m FDE versus 1.32\,m and 3.97\,m for Qwen-Drive-SFT. Autoregressive LaVLA obtains 2.58\,m and 7.49\,m, slightly improving on OneVL but remaining above Qwen-Drive-SFT. The planner variant therefore provides the strongest open-loop performance in this comparison.

\begin{table}[t]
    \centering
    \small
    \setlength{\tabcolsep}{3pt}
    \begin{tabularx}{\columnwidth}{l>{\raggedleft\arraybackslash}X>{\raggedleft\arraybackslash}X}
        \toprule
        Method & ADE(m)$\downarrow$ & FDE(m)$\downarrow$ \\
        \midrule
        Cosmos-Reason~\cite{nvidia2025cosmosreason1} & 2.86 & 7.42 \\
        Coconut~\cite{hao2024training} & 3.29 & 9.48 \\
        SIM-CoT~\cite{wei2026sim} & 3.40 & 9.85 \\
        OneVL~\cite{lu2026xiaomi} & 2.62 & 7.53 \\
        Qwen-Drive (SFT-VQA)~\cite{zhou2026qwendrive10initialstepvisionlanguage} & 5.49 & 10.72 \\
        Qwen-Drive (SFT)~\cite{zhou2026qwendrive10initialstepvisionlanguage} & 1.32 & 3.97 \\
        \midrule
        \rowcolor{blue!6}
            \textbf{LaVLA} & 2.58 & 7.49 \\
        \rowcolor{blue!6}
            \textbf{LaVLA + Planner} & \textbf{1.21} & \textbf{3.88} \\
        \bottomrule
    \end{tabularx}
    \caption{\textbf{Open-loop planning on PAI-AV.} Errors are in meters. Qwen-Drive denotes the 1.0-4B model.}
    \label{tab:benchmark_pai_av}
\end{table}

\noindent\textbf{Closed-loop evaluation on AlpaSim.}
As shown in~\cref{tab:alpasim_results}, we evaluate LaVLA on 300 closed-loop scenarios. LaVLA + Planner leads the listed methods in overall and at-fault AlpaSim Scores (0.16 and 0.25) and progress (40.0\%), while reducing overall close-encounter and off-road rates relative to Qwen-Drive-SFT. 

\begin{table}[t]
    \centering
    \small
    \setlength{\tabcolsep}{3pt}
    \begin{tabularx}{\columnwidth}{l>{\raggedleft\arraybackslash}X>{\raggedleft\arraybackslash}X>{\raggedleft\arraybackslash}X>{\raggedleft\arraybackslash}X>{\raggedleft\arraybackslash}X>{\raggedleft\arraybackslash}X}
        \toprule
        \multirow{2}{*}{Method}
        & \multicolumn{2}{c}{CER$\downarrow$}
        & \multirow{2}{*}{OR$\downarrow$}
        & \multirow{2}{*}{Prog.$\uparrow$}
        & \multicolumn{2}{c}{Score$\uparrow$} \\
        \cmidrule(lr){2-3}\cmidrule(lr){6-7}
        & All & AF & & & All & AF \\
        \midrule
        OneVL~\cite{lu2026xiaomi} & 48.0 & 26.0 & \textbf{10.0} & 36.0 & 0.12 & 0.17 \\
        QD-VQA~\cite{zhou2026qwendrive10initialstepvisionlanguage} & 40.0 & \textbf{12.0} & 26.0 & 36.5 & 0.09 & 0.17 \\
        QD-SFT~\cite{zhou2026qwendrive10initialstepvisionlanguage} & 58.7 & 13.3 & 41.3 & 36.2 & 0.10 & 0.19 \\
        \midrule
        \rowcolor{blue!6}
            \textbf{LaVLA} & 38.3 & 17.7 & 23.7 & 39.7 & 0.11 & 0.20 \\
        \rowcolor{blue!6}
            \textbf{LaVLA + P} & \textbf{37.7} & 17.3 & 20.0 & \textbf{40.0} & \textbf{0.16} & \textbf{0.25} \\
        \bottomrule
    \end{tabularx}
    \caption{\textbf{Closed-loop planning on 300 PAI-AV-NuRec 26.02 scenarios using AlpaSim}. QD: Qwen-Drive-1.0-4B; VQA: SFT-VQA; +P: diffusion planner. CER/OR/Prog.: close-encounter rate/off-road rate/progress (\%); AF: at-fault.}
    \label{tab:alpasim_results}
\end{table}

\subsection{Ablation Studies}
\label{sec:ablation}
We ablate supervision construction, decoder design, and reconstruction weighting on NAVSIM's \textit{navtest} split.

\begin{figure}[t]
    \centering
    \includegraphics[width=\columnwidth]{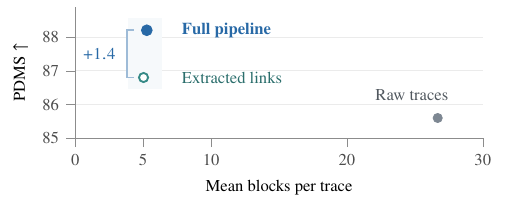}
    \caption{\textbf{Effect of evidence--action link supervision construction.} Raw traces contain an average of 26.68 blocks and achieve 85.6 PDMS. Extracting evidence--action links reduces the trace length to 5.03 blocks while improving PDMS to 86.8. Our full pipeline increases PDMS to 88.2 with a comparable trace length of 5.27 blocks. The bracket highlights the 1.4 PDMS improvement achieved by our pipeline over extracted links at comparable trace lengths.}
    \vspace{-4mm}
    \label{fig:supervision_ablation}
\end{figure}

\noindent\textbf{Reasoning-supervision construction.}
As shown in~\cref{fig:supervision_ablation}, with uniform reconstruction weights, extracting evidence--action links from raw Qwen-Drive-1.0-4B traces shortens supervision and improves latent-CoT PDMS from 85.6 to 86.8. Traces without links fall back to planning-relevant observation blocks. Extraction reduces the block-level factual-error rate from 12.58\% to 3.90\% but does not eliminate errors. Generation and verification in the full pipeline yield 88.2 PDMS, adding 1.4 points at a similar length (5.27 versus 5.03 blocks).

\noindent\textbf{Auxiliary decoder design.}
In~\cref{tab:decoder_ablation}, removing the visual-feature prefix under uniform cross-entropy improves PDMS from 86.1 to 87.7 for 4B and from 87.4 to 88.2 for 0.8B, despite higher correct-latent reconstruction loss. With latent-only conditioning, smaller capacity improves planning under both weighting schemes; under evidence-oriented weights, reducing 4B to 0.8B raises PDMS from 88.5 to 89.6 and $\bar G$ from 0.957 to 1.406. These comparisons favor restricted capacity and latent-only conditioning over minimizing reconstruction loss alone.

\begin{table}[t]
    \centering
    \small
    \setlength{\tabcolsep}{3pt}
    \begin{tabularx}{\columnwidth}{lcc>{\raggedleft\arraybackslash}X>{\raggedleft\arraybackslash}X>{\raggedleft\arraybackslash}X}
        \toprule
        Decoder & Vision & Loss & PDMS$\uparrow$ & $\bar\ell_Z$ & $\bar G$ \\
        \midrule
        4B & \cmark & CE & 86.1 & 0.659 & 0.594 \\
        4B & \xmark & CE & 87.7 & 1.643 & 0.465 \\
        0.8B & \cmark & CE & 87.4 & 0.681 & 0.694 \\
        0.8B & \xmark & CE & 88.2 & 1.352 & 0.585 \\
        \midrule
        4B & \xmark & Ours & 88.5 & 0.778 & 0.957 \\
        \rowcolor{blue!6}
            0.8B & \xmark & Ours & \textbf{89.6} & 0.758 & 1.406 \\
        \bottomrule
    \end{tabularx}
    \caption{\textbf{Auxiliary decoder ablation.} Vision indicates a direct visual-feature prefix. CE denotes uniform weights.}
    \label{tab:decoder_ablation}
\end{table}

\noindent\textbf{Evidence-oriented reconstruction weights.}
As shown in~\cref{tab:crr_ablation}, using the 0.8B decoder without visual inputs and $\alpha=0.5$, probability-only and mismatch-loss-only weighting reach 89.2 and 88.8 PDMS, respectively, versus 88.2 with uniform weights. Combining both factors performs best at 89.6. The combined objective also increases $\bar G$ from 0.585 to 1.406, supporting improved planning alongside greater reconstruction dependence on correct latents.

\begin{table}[t]
    \centering
    \small
    \setlength{\tabcolsep}{3pt}
    \begin{tabularx}{\columnwidth}{l>{\raggedleft\arraybackslash}X>{\raggedleft\arraybackslash}X>{\raggedleft\arraybackslash}X>{\raggedleft\arraybackslash}X}
        \toprule
        Weight $\hat w_n$ & PDMS$\uparrow$ & $\bar\ell_Z$ & $\bar\ell_{\tilde Z}$ & $\bar G$ \\
        \midrule
        $1$ & 88.2 & 1.352 & 1.937 & 0.585 \\
        $p_n^\alpha$ & 89.2 & 0.975 & 1.941 & 0.966 \\
        $\tilde\ell_n$ & 88.8 & 0.894 & 1.599 & 0.705 \\
        \rowcolor{blue!6}
            $p_n^\alpha\tilde\ell_n$ & \textbf{89.6} & 0.758 & 2.164 & 1.406 \\
        \bottomrule
    \end{tabularx}
    \caption{\textbf{Reconstruction-weight ablation.} We use $\alpha=0.5$, $\tilde\ell_n=\ell_n(\tilde{\mathbf h}_Z)$, and per-trace normalization from~\cref{eq:evidence_weights}. Here $\bar\ell_Z$ and $\bar\ell_{\tilde Z}$ denote mean losses under correct and mismatched latent inputs.}
    \vspace{-4mm}
    \label{tab:crr_ablation}
\end{table}

\FloatBarrier
\section{Conclusion}
\label{sec:conclusion}
We presented LaVLA, a framework for learning latent reasoning that supports autonomous-driving trajectory planning. Evidence--action links guide the construction of reasoning supervision, a capacity-bounded auxiliary decoder encourages reconstruction to use the latent pathway, and evidence-oriented weights emphasize tokens that are difficult under mismatched latents but predictable with the correct scene's representations. Experiments on three benchmarks show planning benefits across autoregressive and planner-based outputs. Ablations support the contributions of supervision construction, decoder design, and reconstruction weighting. These benefits do not require future-frame visual supervision or explicit reasoning-text generation at inference. The remaining differences across output mechanisms and closed-loop metrics motivate further work on consistent planning quality across driving conditions.

\section*{LLM Usage Statement}
We used OpenAI Codex to assist with experimental-code refinement and manuscript editing, including language polishing and organization. The use of Qwen-Drive-1.0-4B and GPT-6-Astra for reasoning-supervision construction and verification is described in~\cref{sec:insight1}. The authors retain responsibility for the work.

{
    \small
    \bibliographystyle{ieeenat_fullname}
    \bibliography{main}
}

\end{document}